\documentclass[10pt,twocolumn,letterpaper]{article}
\usepackage[pagenumbers]{cvpr}
\usepackage[T1]{fontenc}
\usepackage{newunicodechar}
\newunicodechar{–}{\textendash}

\usepackage{amsmath,amsfonts,bm}

\def\eqref#1{equation~\ref{#1}}

\def\1{\bm{1}}

\DeclareMathAlphabet{\mathsfit}{\encodingdefault}{\sfdefault}{m}{sl}
\SetMathAlphabet{\mathsfit}{bold}{\encodingdefault}{\sfdefault}{bx}{n}

\usepackage{multirow}
\usepackage{amsthm}
\theoremstyle{definition}
\newtheorem{definition}{Definition}

\newtheorem{proposition}{Proposition}

\usepackage{color,soul}

\definecolor{cvprblue}{rgb}{0.21,0.49,0.74}
\usepackage[pagebackref,breaklinks,colorlinks,allcolors=cvprblue]{hyperref}
\usepackage{amsmath}
\usepackage{balance}
\def\confName{}
\def\confYear{}
\title{Measuring the Value of Interaction Modeling in Human Trajectory Prediction}
\author{Andrew Stratton \qquad Christoforos Mavrogiannis\\
University of Michigan, Ann Arbor, USA\\
{\tt\small arstr@umich.edu, cmavro@umich.edu}}
\begin{document}
\maketitle
\begin{abstract} 
Interaction is prevalent in pedestrian spaces, so modeling it is central for accurate human trajectory prediction. Because interaction is hard to specify analytically, state-of-the-art models learn it implicitly through neural architectures with inter-agent functions. Recent performance gains are routinely credited to better interaction modeling, yet how much interaction contributes beyond individual motion modeling remains untested. Our key insight is that while interaction is hard to measure, its absence can be enforced structurally: a predictor models no interaction if each agent’s forecast is invariant to all other agents’ histories. Observing that human trajectory predictors generally share a structure of layered updates to per-agent states and scene-level variables, we systematically modify them to satisfy this invariance while preserving all other components, and define Interaction Utility as the resulting performance difference. Across four models and two datasets, we study how data availability and inductive biases affect Interaction Utility. We find that (1) Interaction Utility is mostly negative on the widely used ETH/UCY benchmark; (2) it becomes positive and grows with additional data on our new ATC benchmark; and (3) incorporating permutation and geometric equivariance into a recent flow-matching model achieves state-of-the-art performance and Interaction Utility gains as data scales. These results indicate recent benchmark gains do not stem from better interaction modeling, and point to more informative datasets and exploiting symmetries as promising directions for learning interaction.

\end{abstract}

\section{Introduction} \label{sec:intro}

\begin{figure}[t]
    \centering
    \definecolor{teaserpast}{HTML}{ABD9E9}
    \definecolor{teaserfuture}{HTML}{2C7BB6}
    \definecolor{teaserfull}{HTML}{FDAE61}
    \definecolor{teaserrestricted}{HTML}{FFFFBF}
    \definecolor{teaseredge}{HTML}{666666}
    \newcommand{\teaserkey}[2]{\mbox{\setlength{\fboxsep}{0pt}\setlength{\fboxrule}{0.25pt}\raisebox{0.32ex}{\fcolorbox{teaseredge}{#1}{\rule{9pt}{0pt}\rule{0pt}{1.5pt}}}\hspace{0.4em}#2}}
    \newcommand{\teaserpanel}[1]{{\setlength{\fboxsep}{0pt}\setlength{\fboxrule}{0.25pt}\fcolorbox{teaseredge}{white}{\includegraphics[width=\dimexpr\linewidth-0.5pt\relax]{#1}}}}
    {\scriptsize
    \teaserkey{teaserpast}{Observed past}\hspace{1.2em}\teaserkey{teaserfuture}{Ground-truth future}\\[1pt]
    \teaserkey{teaserfull}{MoFlow-SE(2)}\hspace{1.2em}\teaserkey{teaserrestricted}{Non-Interactive MoFlow-SE(2)}\par}
    \vspace{3pt}
    \begin{subfigure}[t]{\linewidth}
        \centering
        \teaserpanel{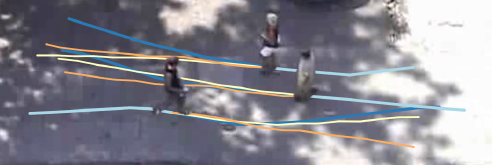}
        \caption{ETH/UCY (Zara1)}
        \label{fig:interaction_restriction_eth_ucy}
    \end{subfigure}\\[4pt]
    \begin{subfigure}[t]{\linewidth}
        \centering
        \teaserpanel{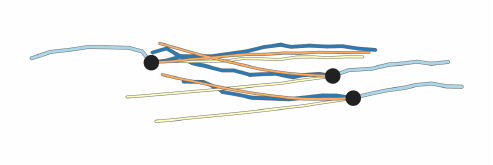}
        \caption{ATC (Area 4)}
        \label{fig:interaction_restriction_atc}
    \end{subfigure}
    \caption{minJADE trajectory comparison between a human motion predictor (MoFlow-SE(2)) and an interaction-ablated version benchmarked on (a) ETH/UCY \citep{lerner2007crowds, pellegrini2009youllnever, gupta2018social} and (b) ATC \citep{brscic2013persontracking}. We find that non-interactive predictors are generally \emph{more accurate} on ETH/UCY, while substantial dataset size increases improves interaction modeling on ATC.}
    \label{fig:interaction_restriction_conceptual}
\end{figure}

Human Trajectory Prediction (HTP) has become a critical component of physical artificial intelligence (AI) applications including mobile robotics and autonomous driving~\citep{rudenko_survey, core-challenges2021}. Pedestrian trajectories in shared spaces are shaped by \emph{interaction}: pedestrians yield, follow, pass, and cooperatively avoid collisions~\citep{helbing1995social, wolfinger1995passing, murakami2022anticipation}, all of which introduce motion dependencies. Correctly modeling these motion dependencies is, therefore, essential for predictors to produce accurate forecasts. Such interactions, however, are challenging to model. They are governed by unobserved intentions and social norms, and are diverse, stochastic, and subtle~\citep{rudenko_survey, core-challenges2021, kothari2022trajnetpp}. The space of possible joint trajectories grows exponentially with the number of agents, while pedestrian datasets are limited, sparse in interaction, and long-tailed \citep{makansi_tail}, presenting challenges for capturing interactions in trajectory data. 

State-of-the-art (SOTA) HTP models are often implemented using Deep Neural Networks (DNNs) whose architectures represent interaction as inter-agent dependencies encoded via pooling \citep{alahi2016social, gupta2018social}, graph convolutions \citep{mohamed2020socialstgcnn, shi2021sgcn}, or attention \citep{girgis2022autobots, fu2025moflow}. Such architectures continue to achieve performance gains on standard benchmarks, which are commonly attributed to improved interaction modeling \citep{gupta2018social,girgis2022autobots, xu2023eqmotion, fu2025moflow}. This attribution, however, is generally unverified. While models may be functionally capable of modeling interaction, performance gains may result from confounding factors like improvements to individual motion modeling, stronger generative objectives, or other design choices.

Prior work compares predictors to Constant Velocity (CV) \citep{scholler_cv, saadatnejad2022sattack}, however comparing to CV does not isolate interaction modeling effects, thus models can score well for other reasons, for instance by simply improving individual motion modeling. Others use Shapley Value-based feature attribution \citep{Makansietal21}, however the approach is limited to single target-agent predictors, requires removing inputs from a model trained to expect them, and requires exponentially many evaluations~\citep{mitchell2022shapley}, introducing sampling error from approximation in practice. 

In this work, we contribute a methodology for systematically measuring the prediction performance attributable to HTP methods' interaction modeling. Despite their diversity, HTP architectures generally share a structure of repeated updates to per-agent states, with inter-agent dependencies introduced through inter-agent functions and shared scene-level variables. Our key insight is that, although it is challenging to define and quantify interaction in HTP models, its absence can be precisely defined and enforced by construction: \emph{a predictor models no interaction if each agent's motion forecast is invariant to all changes in other agent histories}. The shared structure enables enforcing this inter-agent invariance in a systematic way by modifying only those inter-agent functions and shared scene-level variables, yielding a \emph{Non-Interactive Ablation} that retains the original architecture, parameters, objective, and data. We define the performance gap between a model and its Non-Interactive Ablation as \emph{\emph{Interaction Utility}} (IU): a measure of how useful interaction modeling is for a predictor.

We analyze the IU of four HTP models across two benchmarks to empirically characterize \emph{when interaction modeling is useful in HTP}. Our key findings include that (1) SOTA models mainly exhibit \emph{negative} IU on the widely used ETH/UCY benchmark, indicating that learning interaction modeling often \emph{harms} prediction accuracy; (2) IU increases with dataset size on a novel larger-scale ATC dataset-based benchmark, indicating larger datasets are critical to interaction learning (for a qualitative comparison see Fig. \ref{fig:interaction_restriction_conceptual}); (3) Modifying MoFlow, a recent flow-matching based method, to incorporate permutation and $SE(2)$ equivariance achieves SOTA performance along with higher IU and faster IU gains with data scale on ATC, indicating that exploiting domain symmetries is an effective approach to making interaction learning more sample efficient. Our main contributions are the following:
\begin{itemize}
    \item An ablation-based procedure for measuring the value of interaction modeling in HTP.
    \item A novel pedestrian-spaces HTP benchmark based on the ATC dataset that leverages over three orders of magnitude more data than ETH/UCY.
    \item A modified version of MoFlow, MoFlow-SE(2), that adds permutation and $SE(2)$ equivariance, achieving SOTA performance and higher IU than other approaches.
    \item An empirical study evaluating how training data scaling and model architecture symmetries affect the value of interaction learning in HTP models.
\end{itemize}

\section{Related Work}
\label{sec:related}

We discuss related work across methods and benchmarking in HTP, and definitions and studies regarding interaction in different multi-agent systems.

\paragraph{Human Trajectory Prediction.} While early HTP models encoded interaction through hand-designed social rules~\citep{helbing1995social, vandenberg2009reciprocal, karamouzas2014powerlaw}, recent approaches emphasize neural architectures and distribution modeling strategies. Several methods share information across agents via pooling~\citep{alahi2016social,gupta2018social}, graphs~\citep{mohamed2020socialstgcnn,huang2019stgat,trajectron,fang2025nmrf}, or attention~\citep{yuan2021agentformer,girgis2022autobots,fu2025moflow}. Multimodality is captured through deterministic prediction sets~\citep{xu2023eqmotion,shi2023tutr}, parametric Gaussian outputs~\citep{alahi2016social,mohamed2020socialstgcnn,girgis2022autobots}, latent variables~\citep{gupta2018social,trajectron,yuan2021agentformer,fang2025nmrf}, diffusion~\citep{gu2022mid,mao2023led}, or flow matching~\citep{fu2025moflow}. Many of these works attribute their performance gains to improved interaction modeling~\citep{gupta2018social,huang2019stgat,mohamed2020socialstgcnn,yuan2021agentformer,girgis2022autobots,xu2022groupnet,xu2023eqmotion,fang2025nmrf,fu2025moflow}, although such claims are generally not evaluated. Exploiting their shared structure of per-agent states updated through inter-agent functions and shared scene-level variables, we provide a procedure for rigorously evaluating such claims that applies across all of the above models (Sec.~\ref{sec:method}).

Prior work has also explored symmetry exploitation as an inductive bias for HTP, including permutation~\citep{ngiam2022scenetransformer,girgis2022autobots} or $E(2)$~\citep{xu2023eqmotion} equivariance. We adapt the relative pose attention of HiVT~\citep{zhou2022hivt} to produce a permutation and $SE(2)$-equivariant version of MoFlow, and use it to evaluate whether symmetry exploitation provides a useful inductive bias for interaction modeling. 

\paragraph{Benchmarking in HTP.} Progress in HTP is often tracked on pedestrian datasets like ETH~\citep{pellegrini2009youllnever}, UCY~\citep{lerner2007crowds}, and the Stanford Drone Dataset~\citep{robicquet2016socialetiquette}, which capture public spaces through overhead recordings, and robot-centric datasets like JRDB~\citep{martinmartin2023jrdb,saadatnejad2023jrdbtraj}, TH\"OR-MAGNI~\citep{thor_magni} and Bi$^3$~\citep{bi3}, which capture human motion in spaces shared with robots. We focus our evaluation on ETH/UCY due to their widespread adoption and evaluation in prior interaction studies \citep{makansi_tail, Makansietal21, scholler_cv, stratton2026pred2nav}. The above datasets span roughly one to low tens of hours, limiting their range for studying HTP across data scales. The ATC dataset~\citep{brscic2013persontracking} covers 92 days of pedestrian motion in a shopping mall, enabling us to build a benchmark for studying how interaction modeling scales with data. 

Other works analyze benchmarks themselves: \citet{amirian2020opentraj} quantify their prediction complexity, \citet{makansi_tail} expose their long-tailed difficulty, and \citet{dietl2025really} assess their realism. \emph{Interaction Utility} can similarly be viewed as a benchmark diagnostic, measuring whether a benchmark allows benefit from modeling interaction.

\paragraph{Interaction in Multi-Agent Systems.}
The definition of \emph{interaction} largely depends on the context. Social psychology has characterized it as the influence of others' presence on behavior~\citep{allport1954socialpsychology}, interdependence between individuals' outcomes~\citep{thibaut1959groups}, or copresence with or without shared attention~\citep{goffman1963behavior}. In navigation, definitions range from any behavior change caused by another agent~\citep{kruse2013humanaware} to intentional joint action~\citep{singamaneni2024socialsurvey}, while road traffic research requires a shared-space conflict between road users~\citep{markkula2020interactions}, and multi-agent human robot interaction has cast interaction using information flow~\citep{dahiya_interaction_survey}. Heuristic criteria have been used to identify interactive scenarios~\citep{jiang2025interhub, wojcikiewicz2026pedestrian}, while others measure interaction statistically~\citep{noonan2023kinematic, tolstaya_interactions}. Multi-Agent Reinforcement Learning similarly quantifies interaction via mutual information~\citep{li2022pmic} or the effect of counterfactual actions and interventions on others~\citep{jaques2019socialinfluence,du2024causalinfluence,pieroth2024influence}. Rather than defining interaction, we characterize the absence of interaction, namely invariance of each agent's forecast to others' histories.

Several studies question whether HTP models capture interaction. \citet{scholler_cv} find constant velocity (CV) prediction competitive with learned models, \citet{saadatnejad2022sattack} expose collision avoidance failures through adversarial perturbations, and robot navigation studies \citep{stratton2026pred2nav, poddar2023pred2nav} find that using learned predictors fails to improve robot navigation over CV predictions. \citet{Makansietal21} use Shapley values to show that neighbor features barely affect single-agent predictions. The above studies have limitations for evaluating interaction modeling effects: CV comparisons do not disentangle improvements attributed to interaction modeling from improvements due to per-agent motion modeling. Shapley attribution is limited to single-agent prediction, removes inputs from models trained to expect them, and requires exponentially many evaluations. Our \emph{Interaction Utility} metric isolates interaction modeling effects, extends to joint HTP models, and avoids the repeated model forward passes of Shapley Value estimation.
\section{Measuring Interaction Utility in HTP} \label{sec:method}

We propose a method for measuring how much interaction modeling contributes to the performance of learned HTP models. Our method is based on a systematic ablation of the interaction component of an HTP model and a comparison of its predictions to those of the original. The observed performance difference quantifies the predictive benefit attributable to interaction modeling.

\subsection{Human Trajectory Prediction} \label{sec:ps}

We consider a set of agents $\mathcal{A}=\{1,\dots,N\}$ navigating a workspace $\mathcal{X} \subseteq \mathbb{R}^2$. \emph{Human Trajectory Prediction} (HTP) is the problem of estimating a probabilistic model $p_{\theta}(Y_{\mathcal{A}} \mid X_{\mathcal{A}}, C)$, where $X_{\mathcal{A}} = (x_1, \dots, x_N)$ and $Y_{\mathcal{A}} = (y_1, \dots, y_N)$ contain respectively the past and future trajectories of agents in $\mathcal{A}$, $C$ includes all remaining inputs that do not depend on any agent (e.g. contextual features), and $\theta$ is a set of model parameters. Following prior work~\citep{fu2025moflow, xu2023eqmotion, fang2025nmrf}, for each agent $i\in\mathcal{A}$, we assume a state history $x_i \in \mathbb{R}^{T_h \times 2}$ of a maximum observation window $T_h$, and a future forecast $y_i \in \mathbb{R}^{T_f \times 2}$  of maximum horizon $T_f$.

\subsection{Modeling Interaction in Neural HTP} \label{sec:modeling_interaction}

In the context of multiagent environments, such as pedestrian spaces and driving domains, interaction has been described as ``information flow between two or more agents... [that] results in change of actions, behavior, or mental state of the agents on the receiving end"~\citep{dahiya_interaction_survey}. HTP models are generally implemented as functions $\hat{Y}_{\mathcal{A}} = f_\theta(X_{\mathcal{A}}, C, \epsilon)$, where $\epsilon$ includes any exogenous randomness, such that $\hat{Y}_{\mathcal{A}} \sim p_\theta(\cdot \mid X_{\mathcal{A}}, C)$ for a \emph{scene} $(X_{\mathcal{A}}, Y_{\mathcal{A}}^{GT}, C)$, where $Y_{\mathcal{A}}^{GT}$ is the GT future. Neural HTP models then represent such information flows through functions of variables that express dependencies between agents~\citep{girgis2022autobots, fu2025moflow, fang2025nmrf, xu2023eqmotion, alahi2016social, gupta2018social}. Such functional relationships can be described as follows:
\begin{equation}
\begin{split}
    h_i^{\ell+1}
    &= F_\theta^\ell(h_i^\ell,
        H_{\mathcal A\setminus\{i\}}^\ell, x_i,
        X_{\mathcal A\setminus\{i\}}, Z_{\mathcal{V}}^\ell ,C, \epsilon)\mbox{,}\\
    z_j^{\ell+1}
    &= S_\theta^\ell(z_j^\ell, Z_{\mathcal V}^\ell, H_{\mathcal A}^\ell, X_{\mathcal A}, C, \epsilon)\mbox{,}\label{eq:network}
\end{split}
\end{equation}
where: 
\begin{itemize}
    \item $H^{\ell}_{\mathcal{A}} = (h^{\ell}_1, ..., h^{\ell}_N)$ are per-agent hidden states at the $\ell$-th layer of the network.
    \item $F_\theta^\ell$ are functions that update agent hidden states based on other agents. This is where operations such as social pooling, message passing, and cross-agent attention enter.
    \item $Z_{\mathcal{V}}^\ell = \{z_j^\ell : j \in \mathcal{V}\}$ is a set of scene-level variables shared by all agents \emph{that are also a function of all agents in the scene}. Examples include a latent variable describing the joint ``mode'' of the scene, inferred from all agents' histories and then conditioning every agent's prediction, or a mean agent feature used for normalization, as in EqMotion~\citep{xu2023eqmotion}. The agent-dependence arises through update functions $S_\theta^\ell$.
\end{itemize}
These functions comprise a subset of full networks: architectures must also initialize the agent hidden states $H^{0}_{\mathcal{A}}$ and output the predictions $Y_{\mathcal{A}}$ from the final hidden states and scene-level variables. Models frequently include additional update functions for per-agent motion, for instance MoFlow~\citep{fu2025moflow} includes cross-agent attention but also includes cross-mode attention separately within each agent. We thus assume that all such remaining functions in the network introduce no inter-agent dependence.

Intuitively, Eq.~(\ref{eq:network}) exposes two routes by which information can pass between agents: \emph{directly}, when $F_\theta^\ell$ uses agents' states and histories, and \emph{indirectly}, when $S_\theta^\ell$ aggregates across agents into a shared $z_j$ that $F_\theta^\ell$ then reads. Since variables in $C$ carry no information about any agent, they cannot transmit interaction.

\subsection{Ablating Interaction in HTP Models}

Identifying the effects of interaction modeling requires isolating it: we propose to do so by comparing models against ablations that are identical except that they model no interaction. There exist many ways to ablate the interactive capabilities of models. Completely removing inter-agent functions may also remove per-agent capacity, as these functions often process each agent's own state. Dropping neighbors from a trained model at test time keeps the architecture intact but introduces a distribution shift that may affect results. Furthermore, hand-designing ablations for individual models may lead to results that reflect individual design choices, making fair cross-model comparisons challenging. We therefore require an ablation that (i) removes all inter-agent dependence, (ii) leaves every computation on an agent's own information in place, and (iii) is determined by the model itself, making it \emph{systematic} across architectures. To this end, we propose the following definition of a \emph{Non-Interactive Ablation}, which exploits the shared structure defined in Eq. (\ref{eq:network}).

\begin{figure}[t]
    \centering
    \includegraphics[width=\linewidth]{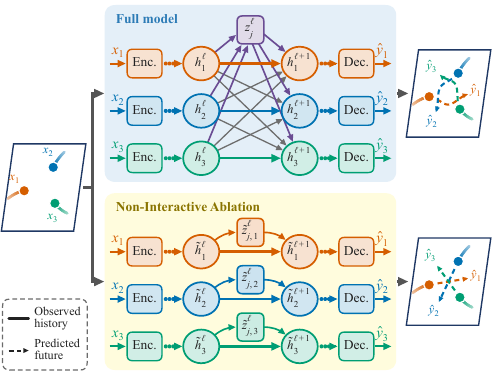}
    \caption{Conceptual overview of the \emph{Non-Interactive Ablation} of an HTP model. \textbf{Top:} in a model of the form of Eq.~(\ref{eq:network}), each agent's hidden-state update uses the other agents' states (gray) and scene-level variables $z_j$ that depend on all agents. \textbf{Bottom:} the Non-Interactive Ablation removes the other agents from every update and splits each $z_j$ into per-agent variables $\tilde{z}_{j,i}$, making each agent's prediction invariant to the other agents (Prop.~\ref{prop:invariance}).}
    \label{fig:nia}
\end{figure}

\begin{definition}[Non-Interactive Ablation]
\label{def:nia}
Let $p_\theta$ be an HTP model of the form of Eq.~(\ref{eq:network}). The \emph{Non-Interactive Ablation} $p^{\mathrm{NI}}_\theta$ of $p_\theta$ removes all other agents from the inputs of both update functions and replaces each scene-level variable $z_j$ with agent-specific variables $\{\tilde{z}_{j,i} : i \in \mathcal{A}\}$, giving $\tilde{Z}_{\mathcal{V},i}^\ell = \{\tilde{z}_{j,i}^\ell : j \in \mathcal{V}\}$:
\begin{equation}
\begin{split}
    \tilde{h}_i^{\ell+1}
    &= F_\theta^\ell\big(\tilde{h}_i^\ell, \emptyset, x_i, \emptyset, \tilde{Z}_{\mathcal{V},i}^\ell, C, \epsilon\big)\mbox{,}\\
    \tilde{z}_{j,i}^{\ell+1}
    &= S_\theta^\ell\big(\tilde{z}_{j,i}^\ell, \tilde{Z}_{\mathcal{V},i}^\ell, \{\tilde{h}_i^\ell\}, \{x_i\}, C, \epsilon\big)\mbox{,}
\end{split}
\label{eq:nia}
\end{equation}
where we assume that $F_\theta^\ell$ and $S_\theta^\ell$ admit empty and singleton agent sets, as pooling, message passing, and attention do.
\end{definition}
The Non-Interactive Ablation predicts the future motion of each agent as if they were alone in the scene: other agents are removed from the update functions, and each $\tilde{z}_{j,i}$ takes the value $z_j$ would have in that single-agent scene. Fig. \ref{fig:nia} contains a conceptual overview. By construction, this ablation removes all possible inter-agent dependencies, satisfying the requirement (i). We formalize this as invariance of each agent's predictions to changes in others:
\begin{proposition}[Invariance to other agents]
\label{prop:invariance}
We define $f_\theta^{NI}(X_{\mathcal{A}}, C, \epsilon)$ as the functional form of $p_\theta^{NI}$. For any agent $i \in \mathcal{A}$, any joint histories $X_{\mathcal{A}}, X'_{\mathcal{A}}$ with $x_i = x'_i$, and any $C, \epsilon$, we define $y_i = f_{\theta, i}^{\mathrm{NI}}(X_{\mathcal{A}}, C, \epsilon)$ and $y'_i = f_{\theta, i}^{\mathrm{NI}}(X'_{\mathcal{A}}, C, \epsilon)$ as the predictions for agent $i$. We then have:
\begin{equation}
    y_i = y'_i
\end{equation}
\end{proposition}
\begin{proof}
By induction over $\ell$; see Appendix~\ref{app:invariance_proof}.
\end{proof}

By keeping every function and parameter of the original model and removing only the inputs from other agents, the \emph{Non-Interactive Ablation} leaves all per-agent modeling in place, satisfying (ii). Because the ablation is determined entirely by the model's own update functions, it requires no model-specific design choices, satisfying (iii). We train each \emph{Non-Interactive Ablation} from scratch with the same loss and data as the original model, ensuring that it experiences no additional distribution shift. Comparisons between an HTP model and its \emph{Non-Interactive Ablation} thus isolate the effects of interaction learning within the model.

\subsection{The Interaction Utility Metric} \label{sec:iu}

We quantify the effect of interaction modeling on prediction performance as the performance gap between a model and its \emph{Non-Interactive Ablation}. Since a wide variety of performance metrics have been proposed for HTP~\citep{rudenko_survey, weng2023jointmetrics, shahroudi2024energyscore}, we define this gap for a generic metric:
\begin{definition}[\emph{Interaction Utility}]
\label{def:iu}
Let $\mathcal{L}(p, Y_{\mathcal{A}})$ be a performance metric scoring a predictive distribution $p$ against a ground-truth future $Y_{\mathcal{A}}$, where lower is better. Let $p_\theta$ be an HTP model and $p^{\mathrm{NI}}_{\theta}$ its Non-Interactive Ablation. For a scene with history $X_{\mathcal{A}}$ and ground-truth future $Y_{\mathcal{A}}$, the \emph{\emph{Interaction Utility}} of $p_\theta$ is
\begin{equation}
    \mathrm{IU}_{\mathcal{L}}
    = \mathcal{L}\big(p^{\mathrm{NI}}_{\theta}(\cdot \mid X_{\mathcal{A}}), Y_{\mathcal{A}}\big)
    - \mathcal{L}\big(p_{\theta}(\cdot \mid X_{\mathcal{A}}), Y_{\mathcal{A}}\big).
    \label{eq:iu}
\end{equation}
\end{definition}
A positive value indicates that interaction modeling improves predictive performance, and a negative value indicates that it degrades performance.

\section{Experiments} \label{sec:exps}

The success of using deep learning to implicitly capture interaction rests on both the available training data and the model architecture used. Thus, we investigate: (1) the \emph{Interaction Utility} achieved by SOTA models on current benchmarks; (2) how \emph{Interaction Utility} changes with scaling training dataset size; (3) whether incorporating inductive biases designed to improve sample efficiency improves \emph{Interaction Utility}. 

\subsection{Benchmarks}

\paragraph{ETH/UCY.} To investigate (1), we use the ETH/UCY benchmark established in \citep{gupta2018social}, which has become the standard used in nearly every subsequent HTP paper \citep{girgis2022autobots, trajectron, salzmann2023hst, xu2023eqmotion, fu2025moflow, fang2025nmrf}. The ETH \citep{pellegrini2009youllnever} and UCY \citep{lerner2007crowds} datasets consist of five subsets (ETH, University, Hotel, Zara 1, and Zara 2) of varying crowd density and environmental structure. We follow the standard training and testing procedure, leaving one dataset out at a time for testing and training on the rest. ETH/UCY spans a total of approximately 54.5 minutes of data~\citep{amirian2020opentraj} and contains 4342 trajectories.

\begin{figure}[t]
  \centering
  \includegraphics[width=\linewidth]{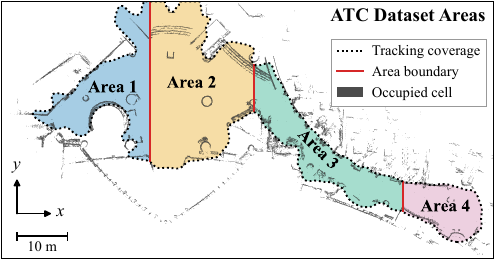}
  \caption{The area splits in our ATC benchmark. Three vertical boundaries (red) divide the mall into four areas with distinct environmental characteristics.
  }
  \label{fig:atc_areas}
\end{figure}

\paragraph{ATC.} To investigate (2), we require a new benchmark, as there does not exist a commonly used HTP benchmark captured in pedestrian areas with significantly larger scale than ETH/UCY. To meet this need, we propose a novel benchmark developed using the ATC \citep{brscic2013persontracking} dataset, which consists of 92 days worth of pedestrian motion data captured over a large area of a shopping mall. Critically, the leave-one-out structure of ETH/UCY does not just evaluate within-distribution prediction performance, but evaluates performance under different environment layouts. To reproduce this setting, we split ATC into four non-overlapping areas representing distinct static environment configurations, shown in Fig. \ref{fig:atc_areas}. The trajectories for each area are taken from different collection days to ensure they are also temporally distinct. The resulting benchmark utilizes a total of over 1700 hours of trajectory data, expanding the scope beyond ETH/UCY by over three orders of magnitude and enabling an investigation of HTP in pedestrian spaces at scales beyond prior work. Reported results, as with ETH/UCY, leave out the labeled area for training and use that area for testing. 

We investigate scaling beginning from the (approximate) number of scenes of the ETH/UCY benchmark and increase training dataset size in the following set: $\{3200, 6400, 12800, 25600, 51200\}$, testing on a subset of constant size $12800$ for all training set sizes. The largest size corresponds to a training set of over 284 hours of data. We keep model capacity constant to isolate the effect of dataset size.

\subsection{Models}

\textbf{Existing models.} We select a set of recent state of the art approaches to both demonstrate Non-Interactive Ablations of distinct architectures, and investigate how \emph{Interaction Utility} differs across model architectures and training objectives. For specific details on each Non-Interactive Ablation, refer to Appendix~\ref{app:nia_details}:
\begin{itemize}
    \item \textbf{EqMotion.} EqMotion \citep{xu2023eqmotion} is a graph neural network that represents the class of methods which predict a set of future joint trajectories with no uncertainty modeling. It also demonstrates \emph{Interaction Utility} on a model whose Non-Interactive Ablation requires replacing a shared scene-level variable, its mean feature over all agents, with per-agent variables.
    \item \textbf{NMRF.} NMRF \citep{fang2025nmrf} is a graph neural network that uses a Markov Random Field to model joint trajectories. It uses a two-stage framework with two CVAEs, representing the broader class of latent variable models~\citep{gupta2018social, trajectron, yuan2021agentformer}.
    \item \textbf{MoFlow.} MoFlow \citep{fu2025moflow} is a transformer-based flow matching-based model representing the broader set of diffusion and flow matching approaches~\citep{gu2022mid, mao2023led}.
\end{itemize}

\paragraph{Incorporating equivariance into MoFlow.} To investigate (3), we evaluate the relationship between \emph{Interaction Utility} and model symmetry exploitation. Equivariance to permutation and geometric symmetries has been demonstrated to be a powerful inductive bias for increasing sample efficiency across domains~\citep{cohen2016group, zaheer2017deepsets, batzner2022nequip, wang2022so2rl, tahmasebi2023invariance, xu2023eqmotion}. To isolate the effects of introducing equivariance constraints, we evaluate them by introducing them to a model that initially has none; we choose MoFlow due to its strong performance. We introduce \textbf{MoFlow-SE(2)}: a permutation and $SE(2)$-equivariant version of MoFlow. For permutation equivariance, we remove the agent-slot embeddings. For $SE(2)$ equivariance, we make two changes to MoFlow. First, each agent's history and future are expressed in their own frame at their last observed position, and predictions are transformed back to the global frame. Second, in every attention layer over agents, we embed the pose of the sender in the receiver's frame with an MLP and add the embedding to the sender's key and value. The inputs of the model are thus invariant to the global pose of the scene, and its predictions are $SE(2)$-equivariant. Our approach adapts the relative-pose attention of \citep{zhou2022hivt}, for more implementation details and a more in-depth comparison, see Appendix~\ref{app:moflow_se2}.

\subsection{Metrics}

We use a set of metrics capturing both prediction performance and interaction modeling. All metrics are computed per scene, then averaged across the test dataset.

\paragraph{Performance metrics.} To evaluate model performance, we adopt minimum Joint Average Displacement Error (minJADE) and minimum Joint Final Displacement Error (minJFDE)~\citep{weng2023jointmetrics}, which measure the distance between predicted and ground-truth positions across all agents in a joint trajectory, averaged over the full horizon and at the final timestep, respectively. Given $K$ joint samples $\hat{Y}^k_{\mathcal{A}} = (\hat{y}^k_1, \dots, \hat{y}^k_N) \sim p(\cdot \mid X_{\mathcal{A}})$, and writing $\hat{y}^k_{i,t}, y_{i,t} \in \mathbb{R}^2$ for the predicted and ground-truth positions of agent $i$ at future step $t$,
\begin{equation}
    \begin{aligned}
        \mathrm{minJADE} &= \min_{k} \frac{1}{N T_f} \sum_{i \in \mathcal{A}} \sum_{t=1}^{T_f} \big\| \hat{y}^{k}_{i,t} - y_{i,t} \big\|_2, \\
        \mathrm{minJFDE} &= \min_{k} \frac{1}{N} \sum_{i \in \mathcal{A}} \big\| \hat{y}^{k}_{i,T_f} - y_{i,T_f} \big\|_2.
    \end{aligned}
    \label{eq:minade}
\end{equation}
Because the minimum is taken over joint samples rather than separately per agent, these metrics evaluate the scene as a whole and can credit coherent multi-agent predictions. Similarly, all Winner-Take-All (WTA)~\citep{gupta2018social} training losses of all methods calculate winning samples at the joint level~\citep{weng2023jointmetrics, fu2025moflow, fang2025nmrf, xu2023eqmotion}.

\paragraph{Interaction metrics.} We evaluate \emph{Interaction Utility} (IU) as our primary metric, using minJADE as its performance metric because it scores entire predicted trajectories (as opposed to minJFDE which only scores the last timestep). To assess whether our methodology arrives at different conclusions than using CV as in prior work \citep{scholler_cv}, we measure Constant Velocity Utility (CVU) which uses constant velocity with sampled angular noise~\citep{scholler_cv} instead of the Non-Interactive Ablation.

\subsection{Hypotheses}

We formalize our expectations about (1-3) below. ETH/UCY is small-scale relative to standard trajectory prediction benchmarks in related areas such as autonomous driving \citep{womd, argoverse2} or sports \citep{zhan2019generating}, has been shown to exhibit a long-tailed data distribution \citep{makansi_tail} and produce HTP models that perform worse than baselines like CV when used for social robot navigation \citep{stratton2026pred2nav}. Thus we expect that despite its widespread use for benchmarking interactive HTP models, existing methods will not have positive IU on ETH/UCY. The long-tailed nature of pedestrian data \citep{makansi_tail}, however, leads us to expect that Non-Interactive Ablations will benefit less from data scaling, as individual motion is already well represented at smaller data scales. Thus we expect data scaling to improve IU. Because we expect introducing symmetries to improve sample efficiency, we further expect that incorporating symmetry exploitation will lead to higher IU. These expectations give us the following hypotheses:
\begin{itemize}
    \item \textbf{H1:} \emph{Interaction Utility} will not be positive on ETH/UCY across all models.
    \item \textbf{H2:} \emph{Interaction Utility} will increase as the dataset size increases on ATC across all models.
    \item \textbf{H3:} MoFlow-SE(2) will have higher \emph{Interaction Utility} than MoFlow across ETH/UCY and ATC.
\end{itemize}

\section{Results}

\begin{table*}[t]
\centering
\scriptsize
\caption{ETH/UCY results. Each split reports minJADE/minJFDE (m, $\downarrow$), then IU/CVU (m, $\uparrow$), with best in \textbf{bold} and positive utilities in \textit{italics}. IU is mostly negative, indicating that interaction modeling often \emph{harms} performance on ETH/UCY; CVU is almost exclusively positive, and so does not identify this result.}
\label{tab:eth_ucy_perf}
\setlength{\tabcolsep}{1.6pt}
\resizebox{\textwidth}{!}{%
\begin{tabular}{@{}l*{6}{cc}@{}}
\toprule
 & \multicolumn{2}{c}{ETH} & \multicolumn{2}{c}{Hotel} & \multicolumn{2}{c}{Univ} & \multicolumn{2}{c}{Zara1} & \multicolumn{2}{c}{Zara2} & \multicolumn{2}{c}{Avg} \\
\cmidrule(lr){2-3}\cmidrule(lr){4-5}\cmidrule(lr){6-7}\cmidrule(lr){8-9}\cmidrule(lr){10-11}\cmidrule(lr){12-13}
Method & ADE/FDE & IU/CVU & ADE/FDE & IU/CVU & ADE/FDE & IU/CVU & ADE/FDE & IU/CVU & ADE/FDE & IU/CVU & ADE/FDE & IU/CVU \\
\midrule
EqMotion & 0.64/\textbf{0.87} & $-$0.097/\textit{0.365} & 0.29/0.48 & $-$0.095/$-$0.027 & 0.68/1.28 & $-$0.167/$-$0.063 & 0.33/0.69 & \textbf{\textit{0.002}}/\textit{0.108} & 0.29/0.60 & $-$0.032/\textit{0.038} & 0.45/0.78 & $-$0.078/\textit{0.084} \\
NMRF & 0.64/1.17 & $-$0.007/\textit{0.358} & \textbf{0.17}/\textbf{0.29} & \textbf{\textit{0.019}}/\textbf{\textit{0.096}} & \textbf{0.59}/\textbf{1.21} & $-$0.021/\textit{0.021} & \textbf{0.30}/0.58 & \textit{0.001}/\textbf{\textit{0.141}} & \textbf{0.26}/\textbf{0.54} & \textbf{$-$0.002}/\textbf{\textit{0.070}} & 0.39/0.76 & \textbf{$-$0.002}/\textit{0.137} \\
\midrule
MoFlow & \textbf{0.57}/0.88 & $-$0.013/\textit{0.427} & 0.21/0.35 & $-$0.016/\textit{0.058} & 0.65/1.33 & \textbf{\textit{0.003}}/$-$0.040 & 0.34/0.67 & $-$0.022/\textit{0.099} & 0.32/0.63 & $-$0.038/\textit{0.010} & 0.42/0.77 & $-$0.017/\textit{0.111} \\
MoFlow-SE(2) & \textbf{0.57}/\textbf{0.87} & \textbf{\textit{0.026}}/\textbf{\textit{0.432}} & 0.19/0.32 & $-$0.012/\textit{0.075} & \textbf{0.59}/\textbf{1.21} & $-$0.033/\textbf{\textit{0.024}} & \textbf{0.30}/\textbf{0.56} & $-$0.006/\textit{0.140} & 0.27/0.55 & $-$0.027/\textit{0.051} & \textbf{0.38}/\textbf{0.70} & $-$0.011/\textbf{\textit{0.144}} \\
\bottomrule
\end{tabular}}
\end{table*}

\begin{figure*}[t]
    \centering
    \includegraphics[width=\textwidth]{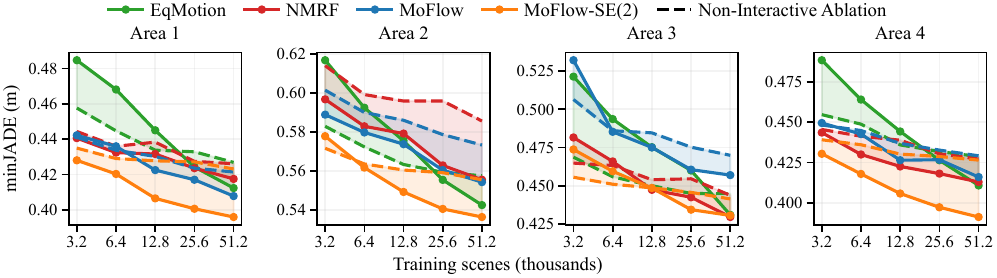}
    \caption{minJADE (m, $\downarrow$) on the four held-out spatial-ATC splits. Shaded regions show the gap between models and their Non-Interactive Ablations. Solid lines lie above their dashed counterparts (interaction modeling hurts accuracy) often at 3.2k training scenes but never by 51.2k, indicating that full models gain more from additional data than their Non-Interactive Ablations.}
    \label{fig:atc_minjade}
\end{figure*}

\begin{figure}[t]
    \centering
    \includegraphics[width=\linewidth]{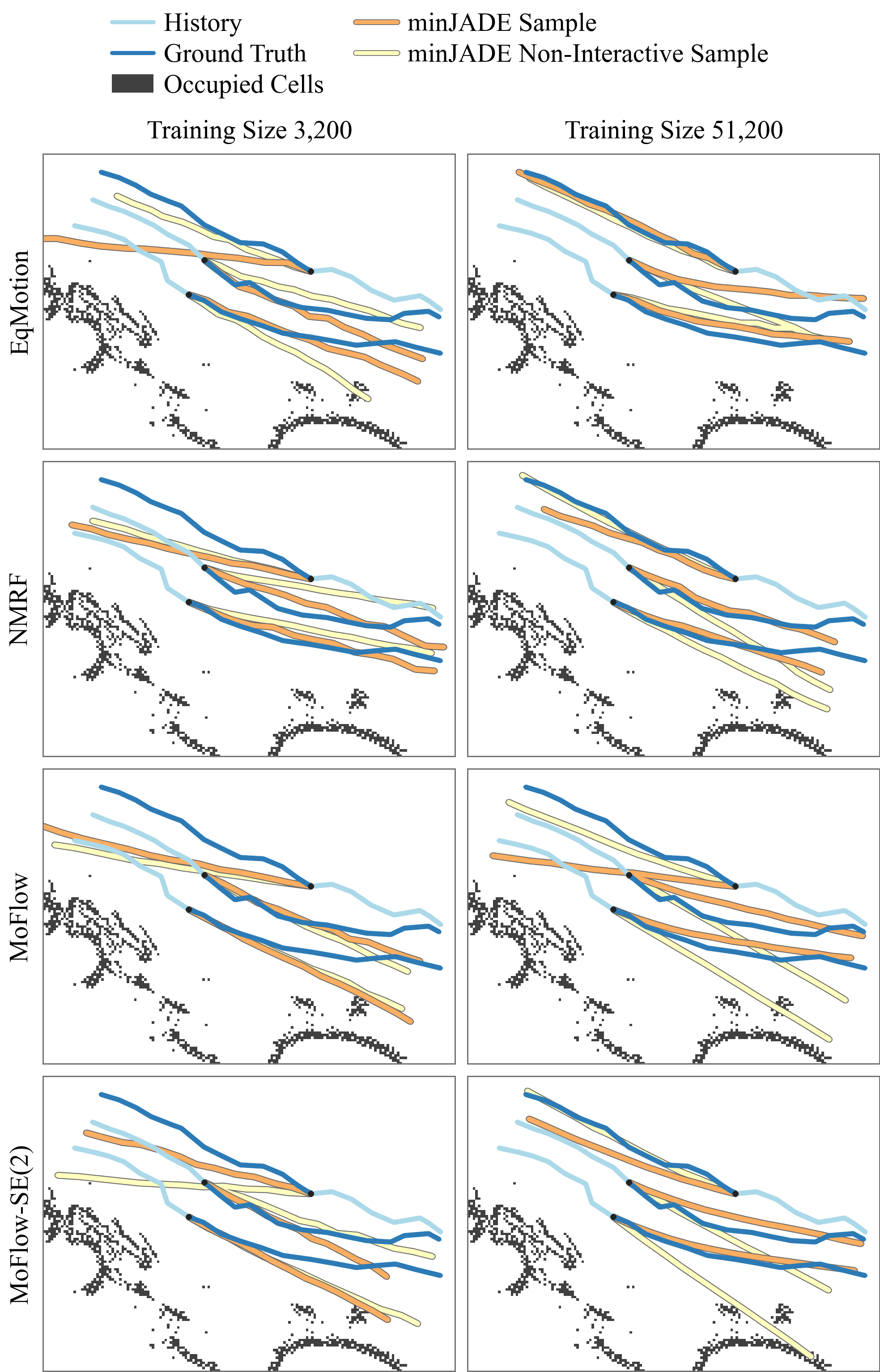}
    \caption{Qualitative predictions during a passing scene in ATC Area 4 for methods and ablations at the smallest (3,200) and largest (51,200) training set sizes. Models that fail to capture avoidance during passing at 3,200 succeed at 51,200.}
    \label{fig:atc_qualitative}
\end{figure}

We report both performance and interaction metrics, and provide statistical analysis for each hypothesis from Sec. \ref{sec:exps}. We model statistical relationships using linear mixed-effects regression models (LMM)~\citep{laird1982random} fit across test scenes, and correct $p$-values using the Holm method~\citep{holm1979simple}. All comparisons use Wald $t$-tests~\citep{wald1943tests, satterthwaite1946approximate}. For full hypothesis testing results see Appendix~\ref{app:hypothesis_tests}.

\subsection{Interaction Modeling Harms Performance on ETH/UCY}

Prediction and interaction metrics on ETH/UCY are reported in Table~\ref{tab:eth_ucy_perf}. We observe varying performance across models, with the best performance from MoFlow-SE(2), followed by NMRF. To evaluate \textbf{H1}, we fit the following LMM to model the IU of predictor $m$ on test scene $w$ as:
\begin{equation}
    \mathrm{IU}_{mw} = \mu_{ms} + b_w + a_{mw} + \epsilon_{mw},
    \label{eq:eth_lmm}
\end{equation}
where $\mu_{ms}$ is a fixed effect for each predictor and held-out split $s$ (capturing differences between splits), $b_w$ is a random effect for each test scene (capturing that every predictor is evaluated on the same scenes), and $a_{mw}$ is a first-order autoregressive term (capturing temporal correlation between consecutive scenes in a recording). We find that the estimated marginal mean IU for all models except NMRF are \emph{significantly negative} ($p < 0.001$), and NMRF's mean is still slightly negative. This indicates that, overall, learned interaction modeling \emph{harmed} prediction accuracy on ETH/UCY. We thus conclude that \textbf{H1} is supported.

To compare with CVU, we fit the same model in Eq. \ref{eq:eth_lmm} and we observe that CVU is significantly \emph{positive} ($p < 0.001$) across all models. This comparison highlights the importance of using IU to isolate attribution to interactin modeling.

\subsection{Dataset Scaling Improves Interaction Modeling}

To evaluate \textbf{H2}, we extend Eq.~\ref{eq:eth_lmm} to ATC:
\begin{equation}
    \mathrm{IU}_{mwk} = \mu_{msk} + b_w + c_{mw} + a_{mwk} + \epsilon_{mwk},
    \label{eq:atc_lmm}
\end{equation}
where $\mu_{msk}$ is a fixed effect for each predictor, held-out area, and training size $N_k$, and the random effect $c_{mw}$ captures repeated evaluation of each scene by the same predictor across training sizes. We first compare the smallest-size ATC results with ETH/UCY to characterize the similarities and differences between the two benchmarks. We observe that, as in the case of ETH/UCY, model performance varies substantially across ATC splits, indicating our ATC benchmark also evaluates different levels of prediction difficulty. We do also see that the average performance across models and splits is substantially worse than on ETH/UCY for the same (approximately) amount of data, suggesting that our ATC benchmark is more challenging. Nonetheless, we find that EqMotion, MoFlow, and MoFlow-SE(2) had significantly negative ($p < 0.001$) IU, although NMRF had significantly positive IU ($p < 0.001$). All models also had positive CVU by fitting Eq. \ref{eq:atc_lmm} ($p < 0.001$) at the smallest dataset size. These similarities indicate the interaction learning characteristics of the two benchmarks are similar.

We summarize each predictor's change in IU per doubling of training data by the least-squares slope of its five means, denoted $\beta_m$. We find, averaged over areas, that $\beta_m$ is significantly positive ($p < 0.001$) for all models, demonstrating that scaling data does improve IU. While IU starts negative on many models and splits at the smallest dataset size, it is positive across all models and splits at the largest dataset size (see Fig. \ref{fig:atc_minjade}). Fig. \ref{fig:atc_qualitative} shows a qualitative example: while interaction modeling does not appear to capture avoidance during passing using 3,200 training scenes, models predict it at 51,200. We find overall that \textbf{H2} is supported.

We additionally note the best-performing model often does not have the highest IU: for instance, with 51,200 training scenes MoFlow-SE(2) outperforms NMRF on ATC2 (0.536 vs.\ 0.555) with lower IU (0.019 vs.\ 0.030), and with 25,600 scenes it outperforms MoFlow on ATC3 (0.434 vs.\ 0.461) with lower IU (0.011 vs.\ 0.015). This highlights that having the best overall performance does not imply the most useful interaction modeling: a model may improve in accuracy over others due to other design decisions.

\subsection{Incorporating Symmetries Improves Interaction Modeling}

We find MoFlow-SE(2) performs substantially better than MoFlow, achieving the best average performance among all methods on both ETH/UCY and ATC at all dataset sizes. Furthermore, while we find no significant pairwise differences in IU between MoFlow-SE(2) and MoFlow across ETH/UCY, we do observe MoFlow-SE(2) has significantly higher average IU at all dataset sizes on ATC ($p < 0.01$), achieving a $57\%$ average increase at the largest dataset size. Finally we find that MoFlow-SE(2) has IU grow significantly faster than MoFlow on ATC ($p < 0.001$), with a $\beta_m$ increase of $47\%$. These results validate that symmetries can provide a useful inductive bias for HTP, and increase the sample efficiency of interaction modeling improvements. We thus find that \textbf{H3} is partially supported.

\section{Discussion}

\textbf{Existing benchmarks may be insufficiently informative for learning interaction modeling.} Our finding that IU was neutral at best, and more often harmful for prediction accuracy on ETH/UCY shows that SOTA methods are generally unable to benefit from interaction modeling on ETH/UCY.  On the other hand, we see different IU improvements with increasing scale across models on ATC, demonstrating that the effects of different interaction modeling choices are observable with more data. Compared to benchmarks in similar domains~\citep{womd, argoverse2, zhan2019generating}, ETH/UCY is extremely small in scale, while also primarily consisting of easily predictable motion~\citep{scholler_cv, makansi_tail, amirian2020opentraj}. Our results provide evidence these properties may make it insufficiently informative for benchmarking interactive HTP models. The differences observed on our ATC benchmark validate that it serves as a useful alternative.

\textbf{Prediction accuracy gains are not generally attributable to better interaction modeling.} Our observations that IU was often negative, and that the best performing models on several splits of ETH/UCY and ATC did not have the best IU show that, contrary to claims in prior work~\citep{xu2023eqmotion, fang2025nmrf, fu2025moflow}, performance gains achieved by recent models are often not due to benefits from capturing interaction. Our IU metric provides a rigorous way to support claims regarding the effectiveness of interaction modeling methods in future work.

\textbf{Dataset scaling and symmetry exploitation benefit interaction modeling.} Our finding that IU increased significantly with training set size for all models, becoming positive across all models and splits at the largest scale, shows that dataset scale is a key requirement for learning useful interaction models, motivating the development of larger HTP datasets. The higher IU and faster IU growth of MoFlow-SE(2) relative to MoFlow on ATC further show that symmetry exploitation is an effective inductive bias for interaction modeling in HTP, improving its sample efficiency. %

\textbf{Limitations and future work.} We restrict our study to pedestrian spaces; other multi-agent domains such as sports~\citep{zhan2019generating, xu2025sportstraj} may exhibit different \emph{Interaction Utility} properties and warrant future study. We evaluate only a subset of recent models, as exhaustive evaluation is infeasible; our selection balances SOTA performance with diversity of architectures and training objectives. Our scaling study also does not reach the scale of studies in other domains~\citep{kaplan2020scaling, sun2017revisiting, lin2025datascaling, baniodeh2025scaling}. It nonetheless extends far beyond existing HTP benchmarks, and no larger pedestrian datasets currently exist to support a broader study. Our procedure applies directly to larger datasets as they become available, at which point our experiments could be revisited. While our experiments focused on learning for HTP, IU applies more broadly to any multi-agent predictor in which inter-agent dependence can be structurally ablated, making it a general tool for evaluating interaction modeling beyond learning-based HTP.

\section*{LLM Usage Statement}

GPT 6 Astra from OpenAI and Claude Opus 5.5 and Fable 5.1/5.2 from Anthropic were used both to write content and develop figures edited and approved by the authors, and to refine writing and figures produced by the authors. The same models were used to identify references used by the authors. The same models were used to implement methods, experiments, analysis, and format datasets, reviewed by authors. Preparation of research ideas, hypotheses, claims and conclusions were author produced, with the same models used to verify the validity of claims.

{
    \small
    \balance
    \bibliographystyle{ieeenat_fullname}
    \bibliography{references}
}

\clearpage
\maketitlesupplementary
\appendix

\section{Proof of Proposition~\ref{prop:invariance}} \label{app:invariance_proof}

\theoremstyle{definition}
\newtheorem*{propinvariance}{Proposition~\ref{prop:invariance}}

\begin{propinvariance}[Invariance to other agents]
We define $f_\theta^{\mathrm{NI}}(X_{\mathcal{A}}, C, \epsilon)$ as the functional form of $p_\theta^{\mathrm{NI}}$, as in Sec.~\ref{sec:modeling_interaction}. For any agent $i \in \mathcal{A}$, any joint histories $X_{\mathcal{A}}, X'_{\mathcal{A}}$ with $x_i = x'_i$, and any $C, \epsilon$, we define $y_i = f_{\theta, i}^{\mathrm{NI}}(X_{\mathcal{A}}, C, \epsilon)$ and $y'_i = f_{\theta, i}^{\mathrm{NI}}(X'_{\mathcal{A}}, C, \epsilon)$ as the predictions for agent $i$. We then have:
\begin{equation*}
    y_i = y'_i
\end{equation*}
\end{propinvariance}

\begin{proof}
Fix an agent $i \in \mathcal{A}$ and let $\ell = 0, \dots, L$ index the layers. Assume the initialization and output of $f_\theta$ introduce no inter-agent dependence, i.e., that they take the form
\begin{equation}
\begin{split}
    h_i^0 &= F_\theta^{\mathrm{in}}(x_i, C, \epsilon)\mbox{,}\\
    z_j^0 &= S_{\theta,j}^{\mathrm{in}}(C, \epsilon)\mbox{,}\\
    f_{\theta,i}(X_{\mathcal{A}}, C, \epsilon) &= R_\theta\big(h_i^L, Z_{\mathcal{V}}^L, x_i, C, \epsilon\big)\mbox{.}
\end{split}
\label{eq:in_out}
\end{equation}
The Non-Interactive Ablation keeps these functions and, as in Definition~\ref{def:nia}, replaces $h_i$ with $\tilde{h}_i$ and $z_j$ with $\tilde{z}_{j,i}$:
\begin{equation}
\begin{split}
    \tilde{h}_i^0 &= F_\theta^{\mathrm{in}}(x_i, C, \epsilon)\mbox{,}\\
    \tilde{z}_{j,i}^0 &= S_{\theta,j}^{\mathrm{in}}(C, \epsilon)\mbox{,}\\
    f_{\theta,i}^{\mathrm{NI}}(X_{\mathcal{A}}, C, \epsilon) &= R_\theta\big(\tilde{h}_i^L, \tilde{Z}_{\mathcal{V},i}^L, x_i, C, \epsilon\big)\mbox{.}
\end{split}
\label{eq:nia_in_out}
\end{equation}
Under the same assumption, any additional layer is an instance of Eq.~(\ref{eq:network}) whose update functions ignore the other agents, and its ablation is therefore an instance of Eq.~(\ref{eq:nia}).

Let primes denote the variables computed from $X'_{\mathcal{A}}$. We show by induction that, for all $\ell$,
\begin{equation}
    \tilde{h}_i^\ell = \tilde{h}_i^{\prime\,\ell}
    \quad\mbox{and}\quad
    \tilde{z}_{j,i}^\ell = \tilde{z}_{j,i}^{\prime\,\ell}
    \;\;\forall j \in \mathcal{V}\mbox{.}
    \label{eq:nia_hypothesis}
\end{equation}
For $\ell = 0$ and every $j \in \mathcal{V}$, by Eq.~(\ref{eq:nia_in_out}) and $x_i = x'_i$,
\begin{equation*}
\begin{split}
    \tilde{h}_i^0 &= F_\theta^{\mathrm{in}}(x_i, C, \epsilon) = F_\theta^{\mathrm{in}}(x'_i, C, \epsilon) = \tilde{h}_i^{\prime\,0}\mbox{,}\\
    \tilde{z}_{j,i}^0 &= S_{\theta,j}^{\mathrm{in}}(C, \epsilon) = \tilde{z}_{j,i}^{\prime\,0}\mbox{.}
\end{split}
\end{equation*}
If Eq.~(\ref{eq:nia_hypothesis}) holds at layer $\ell$, then $\tilde{Z}_{\mathcal{V},i}^\ell = \tilde{Z}_{\mathcal{V},i}^{\prime\,\ell}$, and by Eq.~(\ref{eq:nia}), for every $j \in \mathcal{V}$,
\begin{equation*}
\begin{split}
    \tilde{h}_i^{\ell+1}
    &= F_\theta^\ell\big(\tilde{h}_i^\ell, \emptyset, x_i, \emptyset, \tilde{Z}_{\mathcal{V},i}^\ell, C, \epsilon\big)\\
    &= F_\theta^\ell\big(\tilde{h}_i^{\prime\,\ell}, \emptyset, x'_i, \emptyset, \tilde{Z}_{\mathcal{V},i}^{\prime\,\ell}, C, \epsilon\big)
    = \tilde{h}_i^{\prime\,\ell+1}\mbox{,}\\
    \tilde{z}_{j,i}^{\ell+1}
    &= S_\theta^\ell\big(\tilde{z}_{j,i}^\ell, \tilde{Z}_{\mathcal{V},i}^\ell, \{\tilde{h}_i^\ell\}, \{x_i\}, C, \epsilon\big)\\
    &= S_\theta^\ell\big(\tilde{z}_{j,i}^{\prime\,\ell}, \tilde{Z}_{\mathcal{V},i}^{\prime\,\ell}, \{\tilde{h}_i^{\prime\,\ell}\}, \{x'_i\}, C, \epsilon\big)
    = \tilde{z}_{j,i}^{\prime\,\ell+1}\mbox{.}
\end{split}
\end{equation*}
Hence Eq.~(\ref{eq:nia_hypothesis}) holds at $\ell = L$, and by Eq.~(\ref{eq:nia_in_out}),
\begin{equation*}
\begin{split}
    y_i
    &= R_\theta\big(\tilde{h}_i^L, \tilde{Z}_{\mathcal{V},i}^L, x_i, C, \epsilon\big)\\
    &= R_\theta\big(\tilde{h}_i^{\prime\,L}, \tilde{Z}_{\mathcal{V},i}^{\prime\,L}, x'_i, C, \epsilon\big)
    = y'_i. \qedhere
\end{split}
\end{equation*}
\end{proof}

\section{Non-Interactive Ablations of Each Model}
\label{app:nia_details}

We describe how the Non-Interactive Ablation of Definition~\ref{def:nia} is instantiated for each model. In every case, the ablation keeps the layers and parameters of the full model, evaluates each inter-agent function ($F_\theta^\ell$ in Eq.~\ref{eq:network}) on the agent alone, and replaces each shared scene-level variable ($Z_{\mathcal{V}}^\ell$) with a per-agent copy. The input preprocessing and the training loss are those of the full model, and the $k$-th joint sample consists of the $k$-th sample of every agent.

\paragraph{EqMotion.} EqMotion~\citep{xu2023eqmotion} is an equivariant graph neural network that maintains an invariant feature and an equivariant geometric feature for every agent, and has $K$ output heads each decode one trajectory per agent. It has three inter-agent functions: (i) a reasoning module that infers an interaction category for every pair of agents; (ii) the geometric feature update of every layer, which aggregates the differences between the agent's geometric feature and those of all other agents, weighted by the pairwise features and categories; and (iii) the invariant feature update of every layer, which aggregates pairwise messages from all other agents. It has scene-level variables in the form of the mean of the geometric features over all agents. The mean is subtracted before and added back after the initial embedding, the attention and nonlinearity of every layer, and the output heads. In the Non-Interactive Ablation, the aggregations in (ii) and (iii) run over an empty set of other agents: the aggregated term of the geometric update vanishes and the invariant update receives a zero message. As no pairs remain, the reasoning module (i) is not evaluated. Each scene mean is replaced with the mean of the agent's own geometric feature, which is the value the scene mean takes when the agent is alone.

\paragraph{NMRF.} NMRF~\citep{fang2025nmrf} models the joint future of a scene as a Markov random field: a graph with one node per agent and an edge between every pair of nearby agents, in which an agent's future depends on the other agents only through learned pairwise functions (potentials) on its edges. It encodes the history of each agent with a convolutional and recurrent encoder and decodes its future with a conditional variational autoencoder in chunks of three timesteps: the first chunk is decoded from the agent's history feature and a latent variable, and each later chunk from a feature of the previous chunk and a new latent variable. It has two inter-agent functions: (i) a self-attention layer over the history features of the agents within 3\,m of each other, and (ii) the pairwise potentials, which are applied between chunks: each agent's feature receives the sum of its potentials, computed from the relative position and inverse distance of every agent currently predicted within 3\,m. The latent variables are sampled separately for every agent and depend on the other agents only through these features, so NMRF has no shared scene-level variables. In the Non-Interactive Ablation, the attention layer (i) attends only to the agent itself, and the sum of potentials (ii) runs over an empty set of neighbors and is therefore zero.

\paragraph{MoFlow.} MoFlow~\citep{fu2025moflow} is a transformer denoiser trained with flow matching: conditioned on the agents' histories, it transforms Gaussian noise into $K$ joint trajectory samples, keeping one token for every agent and sample. Its inter-agent functions are four groups of self-attention layers over the agents of a scene: the social transformer and the context encoder, which both act on the history embeddings, the attention over the embeddings of the noisy future trajectories, and the agent attention of every decoder block. All other layers, including the attention across the $K$ samples of an agent, act on each agent separately. MoFlow has no shared scene-level variables; its only scene-level quantity is the confidence of each joint sample, the mean of per-agent logits, which is an output that does not influence the trajectories. In the Non-Interactive Ablation, every attention layer over agents is masked so that each agent attends only to itself.

\paragraph{MoFlow-SE(2).} MoFlow-SE(2) has the same stages as MoFlow, with each agent's history and future expressed in that agent's own frame, and embeddings of the sender's pose relative to the receiver's added to the sender's key and value during attention. Thus the Non-Interactive Ablation is the same: every attention layer over agents is masked so that each agent attends only to itself.

\section{Relative-Pose Attention in MoFlow-SE(2)}
\label{app:moflow_se2}

In MoFlow-SE(2), every attention layer over agents is conditioned on the pose of the sender $j$ relative to the receiver $i$. An MLP $\phi^\ell$ specific to layer $\ell$ embeds this relative pose $\rho_{ij}$ into one vector for the key and one for the value, which are added to the projections of the sender's hidden state $h_j$:
\begin{equation}
\begin{aligned}
    \rho_{ij} &= \big[R_i(p_j - p_i),\, \mathrm{vec}(R_i R_j^\top)\big],\\
    (e^K_{ij}, e^V_{ij}) &= \phi^\ell(\rho_{ij}),\\
    q_i &= W_Q h_i,\\
    k_{ij} &= W_K h_j + e^K_{ij},\\
    v_{ij} &= W_V h_j + e^V_{ij},\\
    m_i &= \textstyle\sum_{j} \mathrm{softmax}_j\big(q_i^\top k_{ij} / \sqrt{d}\big)\, v_{ij},\\
    \hat{h}_i &= \mathrm{LN}\big(h_i + W_O m_i\big),
\end{aligned}
\label{eq:se2_attn}
\end{equation}
where $p_i$ and $\theta_i$ are the last observed position and heading\footnote{The heading of an agent with zero observed velocity is undefined. We set $R_i = I$ for its own trajectory and, within $\rho_{ij}$, use the frame whose $x$-axis points at the other agent; the predictions of such an agent are equivariant to translations only.} of agent $i$, $R_i$ is the rotation by $-\theta_i$ that maps global vectors into the frame of agent $i$, and $\mathrm{LN}$ is layer normalization.

This conditioning follows the global interaction module of HiVT~\citep{zhou2022hivt}, which embeds the same relative pose, parameterized by $R_i(p_j - p_i)$ and the cosine and sine of $\theta_j - \theta_i$, and concatenates the embedding to $h_j$ before the key and value projections, which is equivalent to adding a projection of it afterwards. Unlike HiVT, which uses a single embedding MLP, fuses $m_i$ with $h_i$ through a learned gate, and applies this module at a single stage, to the per-agent embeddings output by its encoder, MoFlow-SE(2) omits the gate and keeps the residual update of MoFlow, has a distinct embedding MLP for each layer, and applies the conditioning in every attention layer over agents, including those over the noisy future trajectories to perform $SE(2)$ equivariant flow matching.

These layers are the four groups of attention over agents in MoFlow (Appendix~\ref{app:nia_details}): the social transformer and context encoder over the history embeddings, the attention over the noisy future embeddings, and the agent attention of every decoder block. Since the hidden states of agent $i$ are computed from its trajectory in its own frame and $\rho_{ij}$ depends only on the pose of $j$ relative to $i$, every input of the network is invariant to rotations and translations of the scene, and transforming the predictions back to the global frame with $p_i$ and $R_i$, which move with the scene, makes them $SE(2)$-equivariant.

\section{Prediction Implementation Details}
\label{app:implementation}

\paragraph{Common settings.} All models observe 8 timesteps and predict the following 12, and a scene consists of the agents (at most 20) present for all 20 timesteps. For each model we adopt the hyperparameters of its released ETH/UCY configuration and keep them fixed, without tuning them for our experiments; MoFlow-SE(2) uses the hyperparameters of MoFlow. Each Non-Interactive Ablation is trained from scratch with the same hyperparameters, training data, and number of epochs as its full model. All models are trained with one fixed random seed and evaluated with $K=20$ joint samples, using the checkpoint with the lowest validation minJADE. The constant-velocity baseline (CV) follows \citet{scholler_cv}: each of its $K=20$ samples rotates an agent's last observed velocity by Gaussian angular noise with a standard deviation of $25^\circ$.

\paragraph{ETH/UCY.} We use the standard leave-one-out training, validation, and test splits~\citep{gupta2018social}, sampled at 2.5\,Hz (3.2\,s observed, 4.8\,s predicted). The released configurations of some models set a few hyperparameters, such as the batch size or learning rate, separately for each split, and we keep these per-split values.

\paragraph{ATC.} Each model uses a single configuration for every held-out area and training set size: its ETH/UCY configuration, taking the value used by the majority of the ETH/UCY splits for any hyperparameter that differs between them. The number of training epochs is also the same at every training set size. We keep every tenth tracking timestamp of ATC, which gives a timestep of 0.4\,s, matching ETH/UCY. In each training area, the first 80\% of every recording is used for training and the rest for validation. Training sets contain 3,200, 6,400, 12,800, 25,600, or 51,200 scenes, where each smaller set is a subset of the larger ones, and validation sets are one quarter as large. Every model is tested on the same 12,800 scenes of the held-out area.

\section{Hypothesis Testing Results}
\label{app:hypothesis_tests}

We report the full results of the hypothesis tests discussed in the main text: Table~\ref{tab:tests_eth} for ETH/UCY (\textbf{H1}), Tables~\ref{tab:tests_atc_small}--\ref{tab:tests_atc_large} for ATC (\textbf{H2}), and Table~\ref{tab:tests_h3} for the comparison of MoFlow-SE(2) with MoFlow (\textbf{H3}). All models are Gaussian LMMs fit by restricted maximum likelihood in R~\citep{rcoreteam2025r}, with one observation per predictor and test scene: 13,392 observations from 3,348 scenes on ETH/UCY (Eq.~\ref{eq:eth_lmm}), and 1,024,000 observations from 51,200 scenes across the five training set sizes on ATC (Eq.~\ref{eq:atc_lmm}). The ETH/UCY models are fit with glmmTMB~\citep{brooks2017glmmtmb}. Because of its size, the ATC model is fit with a Kalman filter that evaluates the same likelihood exactly, which we verified against glmmTMB on subsets of the data. The autoregressive term is a separate process for each predictor (and each training set size on ATC) within a recording, with one variance and one correlation shared by all processes. The independent residual $\epsilon$ is not estimated: its variance is fixed at a numerical floor (about $10^{-8}\,\mathrm{m}^2$), as the autoregressive term already contributes a separate deviation to every observation. Results for CVU come from fitting the same models with CVU as the response. Means per model weight the splits of ETH/UCY (computed with emmeans~\citep{lenth2025emmeans}) or the areas of ATC equally. All tests are two-sided Wald $t$-tests with Satterthwaite degrees of freedom~\citep{satterthwaite1946approximate}, and $p$-values are corrected with the Holm method~\citep{holm1979simple} within the family of tests stated in each caption. Confidence limits (CL) are unadjusted 95\% limits. Significance levels are denoted $p < 0.05^{*}$, $p < 0.01^{**}$, and $p < 0.001^{***}$.

\begin{table}[t]
\centering
\small
\caption{Estimated marginal mean IU (top) and CVU (bottom) on ETH/UCY by model. The four tests of each metric are corrected together.}
\label{tab:tests_eth}
\setlength{\tabcolsep}{4pt}
\begin{tabular}{@{}lcccl@{}}
\toprule
Model & Mean (m) & Lower CL & Upper CL & $p$ \\
\midrule
EqMotion & $-$0.0771 & $-$0.0848 & $-$0.0694 & $<$0.001$^{***}$ \\
NMRF & $-$0.0019 & $-$0.0097 & 0.0058 & 0.623 \\
MoFlow & $-$0.0219 & $-$0.0296 & $-$0.0142 & $<$0.001$^{***}$ \\
MoFlow-SE(2) & $-$0.0142 & $-$0.0219 & $-$0.0065 & $<$0.001$^{***}$ \\
\midrule
EqMotion & 0.0838 & 0.0729 & 0.0947 & $<$0.001$^{***}$ \\
NMRF & 0.1407 & 0.1299 & 0.1516 & $<$0.001$^{***}$ \\
MoFlow & 0.1065 & 0.0957 & 0.1174 & $<$0.001$^{***}$ \\
MoFlow-SE(2) & 0.1433 & 0.1325 & 0.1542 & $<$0.001$^{***}$ \\
\bottomrule
\end{tabular}
\end{table}

\begin{table}[t]
\centering
\small
\caption{Mean IU (top) and CVU (bottom) on ATC at 3,200 training scenes by model, averaged over areas. The four tests of each metric are corrected together.}
\label{tab:tests_atc_small}
\setlength{\tabcolsep}{4pt}
\begin{tabular}{@{}lcccl@{}}
\toprule
Model & Mean (m) & Lower CL & Upper CL & $p$ \\
\midrule
EqMotion & $-$0.0368 & $-$0.0377 & $-$0.0360 & $<$0.001$^{***}$ \\
NMRF & 0.0015 & 0.0007 & 0.0024 & $<$0.001$^{***}$ \\
MoFlow & $-$0.0039 & $-$0.0047 & $-$0.0030 & $<$0.001$^{***}$ \\
MoFlow-SE(2) & $-$0.0022 & $-$0.0030 & $-$0.0013 & $<$0.001$^{***}$ \\
\midrule
EqMotion & 0.4595 & 0.4560 & 0.4630 & $<$0.001$^{***}$ \\
NMRF & 0.4967 & 0.4932 & 0.5002 & $<$0.001$^{***}$ \\
MoFlow & 0.4842 & 0.4806 & 0.4877 & $<$0.001$^{***}$ \\
MoFlow-SE(2) & 0.5098 & 0.5063 & 0.5133 & $<$0.001$^{***}$ \\
\bottomrule
\end{tabular}
\end{table}

\begin{table}[t]
\centering
\small
\caption{Change in IU per doubling of training data on ATC, $\beta_m$, by model. The four tests are corrected together.}
\label{tab:tests_atc_slope}
\setlength{\tabcolsep}{4pt}
\begin{tabular}{@{}lcccl@{}}
\toprule
Model & $\beta_m$ (m) & Lower CL & Upper CL & $p$ \\
\midrule
EqMotion & 0.0129 & 0.0127 & 0.0131 & $<$0.001$^{***}$ \\
NMRF & 0.0039 & 0.0036 & 0.0041 & $<$0.001$^{***}$ \\
MoFlow & 0.0046 & 0.0043 & 0.0048 & $<$0.001$^{***}$ \\
MoFlow-SE(2) & 0.0067 & 0.0065 & 0.0070 & $<$0.001$^{***}$ \\
\bottomrule
\end{tabular}
\end{table}

\begin{table}[t]
\centering
\small
\caption{Mean IU on ATC at 51,200 training scenes for each model and held-out area. The sixteen tests are corrected together.}
\label{tab:tests_atc_large}
\setlength{\tabcolsep}{4pt}
\begin{tabular}{@{}lcccl@{}}
\toprule
Model and area & Mean (m) & Lower CL & Upper CL & $p$ \\
\midrule
EqMotion & & & & \\
\quad ATC1 & 0.0146 & 0.0128 & 0.0163 & $<$0.001$^{***}$ \\
\quad ATC2 & 0.0150 & 0.0133 & 0.0167 & $<$0.001$^{***}$ \\
\quad ATC3 & 0.0138 & 0.0121 & 0.0155 & $<$0.001$^{***}$ \\
\quad ATC4 & 0.0179 & 0.0162 & 0.0196 & $<$0.001$^{***}$ \\
\midrule
NMRF & & & & \\
\quad ATC1 & 0.0086 & 0.0069 & 0.0103 & $<$0.001$^{***}$ \\
\quad ATC2 & 0.0301 & 0.0283 & 0.0318 & $<$0.001$^{***}$ \\
\quad ATC3 & 0.0142 & 0.0125 & 0.0159 & $<$0.001$^{***}$ \\
\quad ATC4 & 0.0142 & 0.0125 & 0.0159 & $<$0.001$^{***}$ \\
\midrule
MoFlow & & & & \\
\quad ATC1 & 0.0136 & 0.0119 & 0.0153 & $<$0.001$^{***}$ \\
\quad ATC2 & 0.0190 & 0.0173 & 0.0207 & $<$0.001$^{***}$ \\
\quad ATC3 & 0.0129 & 0.0112 & 0.0146 & $<$0.001$^{***}$ \\
\quad ATC4 & 0.0132 & 0.0114 & 0.0149 & $<$0.001$^{***}$ \\
\midrule
MoFlow-SE(2) & & & & \\
\quad ATC1 & 0.0272 & 0.0255 & 0.0289 & $<$0.001$^{***}$ \\
\quad ATC2 & 0.0191 & 0.0174 & 0.0208 & $<$0.001$^{***}$ \\
\quad ATC3 & 0.0107 & 0.0090 & 0.0125 & $<$0.001$^{***}$ \\
\quad ATC4 & 0.0352 & 0.0335 & 0.0369 & $<$0.001$^{***}$ \\
\bottomrule
\end{tabular}
\end{table}

\begin{table}[t]
\centering
\small
\caption{MoFlow-SE(2) minus MoFlow. Top: difference in mean IU on ETH/UCY and at each ATC training set size (averaged over areas); these six tests are corrected together. Bottom: difference in $\beta_m$ on ATC, corrected across the six pairwise comparisons of $\beta_m$ between the four models.}
\label{tab:tests_h3}
\setlength{\tabcolsep}{4pt}
\begin{tabular}{@{}lcccl@{}}
\toprule
Comparison & Diff. (m) & Lower CL & Upper CL & $p$ \\
\midrule
IU, ETH/UCY & 0.0077 & $-$0.0032 & 0.0186 & 0.166 \\
IU, ATC 3,200 & 0.0017 & 0.0006 & 0.0028 & 0.006$^{**}$ \\
IU, ATC 6,400 & 0.0023 & 0.0012 & 0.0035 & $<$0.001$^{***}$ \\
IU, ATC 12,800 & 0.0043 & 0.0032 & 0.0054 & $<$0.001$^{***}$ \\
IU, ATC 25,600 & 0.0106 & 0.0095 & 0.0117 & $<$0.001$^{***}$ \\
IU, ATC 51,200 & 0.0084 & 0.0073 & 0.0095 & $<$0.001$^{***}$ \\
\midrule
$\beta_m$, ATC & 0.0022 & 0.0019 & 0.0025 & $<$0.001$^{***}$ \\
\bottomrule
\end{tabular}
\end{table}

\section{Full ATC Results}
\label{app:atc_spatial}

Tables~\ref{tab:atc_perf} and~\ref{tab:atc_interaction} report the results of every model on our ATC benchmark for each held-out area and training set size, under the settings of Appendix~\ref{app:implementation}. ATC1-ATC4 identify the held-out area; the other three areas supply the training and validation scenes.

\begin{table*}[t]
\centering
\small
\caption{Prediction performance on ATC for each held-out area and training set size: minJADE/minJFDE (m, $\downarrow$). Best among the models at each training set size in \textbf{bold}.}
\label{tab:atc_perf}
\setlength{\tabcolsep}{6pt}
\begin{tabular}{@{}lrccccc@{}}
\toprule
Method & Train size & ATC1 & ATC2 & ATC3 & ATC4 & Avg \\
\midrule
EqMotion & 3,200 & 0.485/0.739 & 0.617/0.942 & 0.521/0.897 & 0.488/0.794 & 0.528/0.843 \\
 & 6,400 & 0.468/0.711 & 0.592/0.898 & 0.494/0.821 & 0.464/0.738 & 0.505/0.792 \\
 & 12,800 & 0.445/0.661 & 0.575/0.865 & 0.475/0.801 & 0.444/0.706 & 0.485/0.758 \\
 & 25,600 & 0.424/0.624 & 0.555/0.833 & 0.460/0.758 & 0.426/0.674 & 0.467/0.722 \\
 & 51,200 & 0.412/0.600 & 0.543/0.807 & 0.431/\textbf{0.705} & 0.411/0.646 & 0.449/0.689 \\
\midrule
NMRF & 3,200 & 0.441/0.662 & 0.597/0.912 & 0.482/0.815 & 0.444/0.722 & 0.491/0.778 \\
 & 6,400 & 0.432/0.653 & 0.583/0.887 & 0.466/0.788 & 0.430/0.694 & 0.478/0.756 \\
 & 12,800 & 0.432/0.654 & 0.579/0.879 & \textbf{0.447}/\textbf{0.756} & 0.423/0.681 & 0.470/0.743 \\
 & 25,600 & 0.424/0.639 & 0.563/0.852 & 0.442/0.746 & 0.418/0.678 & 0.462/0.729 \\
 & 51,200 & 0.418/0.629 & 0.555/0.841 & \textbf{0.430}/0.719 & 0.413/0.669 & 0.454/0.714 \\
\midrule
MoFlow & 3,200 & 0.442/0.656 & 0.589/0.894 & 0.532/0.928 & 0.449/0.726 & 0.503/0.801 \\
 & 6,400 & 0.436/0.647 & 0.580/0.877 & 0.485/0.835 & 0.443/0.714 & 0.486/0.768 \\
 & 12,800 & 0.422/0.621 & 0.574/0.867 & 0.475/0.819 & 0.426/0.682 & 0.474/0.747 \\
 & 25,600 & 0.417/0.613 & 0.560/0.844 & 0.461/0.792 & 0.427/0.685 & 0.466/0.734 \\
 & 51,200 & 0.408/0.592 & 0.554/0.833 & 0.457/0.788 & 0.416/0.666 & 0.459/0.720 \\
\midrule
MoFlow-SE(2) & 3,200 & \textbf{0.428}/\textbf{0.629} & \textbf{0.578}/\textbf{0.872} & \textbf{0.474}/\textbf{0.810} & \textbf{0.430}/\textbf{0.685} & \textbf{0.477}/\textbf{0.749} \\
 & 6,400 & \textbf{0.420}/\textbf{0.613} & \textbf{0.562}/\textbf{0.846} & \textbf{0.459}/\textbf{0.776} & \textbf{0.418}/\textbf{0.662} & \textbf{0.465}/\textbf{0.724} \\
 & 12,800 & \textbf{0.406}/\textbf{0.589} & \textbf{0.549}/\textbf{0.823} & 0.449/0.768 & \textbf{0.406}/\textbf{0.639} & \textbf{0.453}/\textbf{0.705} \\
 & 25,600 & \textbf{0.401}/\textbf{0.579} & \textbf{0.541}/\textbf{0.809} & \textbf{0.434}/\textbf{0.741} & \textbf{0.397}/\textbf{0.622} & \textbf{0.443}/\textbf{0.688} \\
 & 51,200 & \textbf{0.396}/\textbf{0.572} & \textbf{0.536}/\textbf{0.802} & 0.431/0.737 & \textbf{0.391}/\textbf{0.611} & \textbf{0.439}/\textbf{0.680} \\
\bottomrule
\end{tabular}
\end{table*}

\begin{table*}[t]
\centering
\small
\caption{Interaction metrics on ATC for each held-out area and training set size: IU/CVU (m, $\uparrow$). Best among the models at each training set size in \textbf{bold}; positive utilities in \textit{italics}.}
\label{tab:atc_interaction}
\setlength{\tabcolsep}{6pt}
\begin{tabular}{@{}lrccccc@{}}
\toprule
Method & Train size & ATC1 & ATC2 & ATC3 & ATC4 & Avg \\
\midrule
EqMotion & 3,200 & $-$0.027/\textit{0.547} & $-$0.034/\textit{0.559} & $-$0.053/\textit{0.353} & $-$0.034/\textit{0.380} & $-$0.037/\textit{0.460} \\
 & 6,400 & $-$0.023/\textit{0.563} & $-$0.020/\textit{0.583} & $-$0.038/\textit{0.380} & $-$0.015/\textit{0.404} & $-$0.024/\textit{0.483} \\
 & 12,800 & $-$0.011/\textit{0.586} & $-$0.012/\textit{0.600} & $-$0.025/\textit{0.399} & $-$0.008/\textit{0.424} & $-$0.014/\textit{0.502} \\
 & 25,600 & \textit{0.009}/\textit{0.607} & \textit{0.004}/\textit{0.620} & $-$0.015/\textit{0.414} & \textit{0.005}/\textit{0.442} & \textit{0.001}/\textit{0.521} \\
 & 51,200 & \textit{0.015}/\textit{0.619} & \textit{0.015}/\textit{0.633} & \textbf{\textit{0.014}}/\textit{0.443} & \textit{0.018}/\textit{0.457} & \textit{0.015}/\textit{0.538} \\
\midrule
NMRF & 3,200 & \textit{0.004}/\textit{0.591} & \textbf{\textit{0.017}}/\textit{0.579} & \textbf{$-$0.017}/\textit{0.392} & \textit{0.002}/\textit{0.424} & \textbf{\textit{0.002}}/\textit{0.497} \\
 & 6,400 & \textit{0.004}/\textit{0.599} & \textbf{\textit{0.016}}/\textit{0.593} & $-$0.003/\textit{0.408} & \textit{0.011}/\textit{0.438} & \textbf{\textit{0.007}}/\textit{0.510} \\
 & 12,800 & \textit{0.007}/\textit{0.600} & \textbf{\textit{0.017}}/\textit{0.596} & \textit{0.007}/\textbf{\textit{0.427}} & \textit{0.016}/\textit{0.445} & \textit{0.012}/\textit{0.517} \\
 & 25,600 & \textit{0.004}/\textit{0.608} & \textbf{\textit{0.033}}/\textit{0.613} & \textit{0.012}/\textit{0.432} & \textit{0.012}/\textit{0.450} & \textit{0.015}/\textit{0.526} \\
 & 51,200 & \textit{0.009}/\textit{0.614} & \textbf{\textit{0.030}}/\textit{0.620} & \textbf{\textit{0.014}}/\textbf{\textit{0.444}} & \textit{0.014}/\textit{0.455} & \textit{0.017}/\textit{0.533} \\
\midrule
MoFlow & 3,200 & $-$0.001/\textit{0.589} & \textit{0.013}/\textit{0.587} & $-$0.026/\textit{0.342} & $-$0.001/\textit{0.419} & $-$0.004/\textit{0.484} \\
 & 6,400 & $-$0.002/\textit{0.596} & \textit{0.010}/\textit{0.596} & \textbf{\textit{0.001}}/\textit{0.389} & \textit{0.002}/\textit{0.425} & \textit{0.003}/\textit{0.501} \\
 & 12,800 & \textit{0.008}/\textit{0.609} & \textit{0.012}/\textit{0.602} & \textbf{\textit{0.010}}/\textit{0.399} & \textit{0.010}/\textit{0.442} & \textit{0.010}/\textit{0.513} \\
 & 25,600 & \textit{0.007}/\textit{0.614} & \textit{0.018}/\textit{0.615} & \textbf{\textit{0.015}}/\textit{0.413} & \textit{0.006}/\textit{0.441} & \textit{0.011}/\textit{0.521} \\
 & 51,200 & \textit{0.014}/\textit{0.624} & \textit{0.019}/\textit{0.621} & \textit{0.013}/\textit{0.417} & \textit{0.013}/\textit{0.452} & \textit{0.015}/\textit{0.529} \\
\midrule
MoFlow-SE(2) & 3,200 & \textbf{\textit{0.007}}/\textbf{\textit{0.603}} & $-$0.006/\textbf{\textit{0.598}} & $-$0.018/\textbf{\textit{0.400}} & \textbf{\textit{0.009}}/\textbf{\textit{0.438}} & $-$0.002/\textbf{\textit{0.510}} \\
 & 6,400 & \textbf{\textit{0.009}}/\textbf{\textit{0.611}} & \textit{0.002}/\textbf{\textit{0.614}} & $-$0.008/\textbf{\textit{0.415}} & \textbf{\textit{0.018}}/\textbf{\textit{0.450}} & \textit{0.005}/\textbf{\textit{0.522}} \\
 & 12,800 & \textbf{\textit{0.021}}/\textbf{\textit{0.625}} & \textit{0.011}/\textbf{\textit{0.626}} & 0.000/\textit{0.425} & \textbf{\textit{0.024}}/\textbf{\textit{0.462}} & \textbf{\textit{0.014}}/\textbf{\textit{0.535}} \\
 & 25,600 & \textbf{\textit{0.027}}/\textbf{\textit{0.631}} & \textit{0.019}/\textbf{\textit{0.635}} & \textit{0.011}/\textbf{\textit{0.440}} & \textbf{\textit{0.031}}/\textbf{\textit{0.471}} & \textbf{\textit{0.022}}/\textbf{\textit{0.544}} \\
 & 51,200 & \textbf{\textit{0.027}}/\textbf{\textit{0.636}} & \textit{0.019}/\textbf{\textit{0.639}} & \textit{0.011}/\textit{0.443} & \textbf{\textit{0.035}}/\textbf{\textit{0.477}} & \textbf{\textit{0.023}}/\textbf{\textit{0.549}} \\
\bottomrule
\end{tabular}
\end{table*}

\end{document}